\documentclass[letterpaper,journal]{IEEEtran}
\usepackage{amsmath,amsfonts,amssymb}
\usepackage{algorithmic}
\usepackage{algorithm}
\usepackage{array}
\usepackage{booktabs}
\usepackage[caption=false,font=normalsize,labelfont=sf,textfont=sf]{subfig}
\usepackage{textcomp}
\usepackage{stfloats}
\usepackage{url}
\usepackage{verbatim}
\usepackage{graphicx}
\usepackage{cite}
\usepackage{bm}

\begin{document}

\title{AA-LIO: Axis-Aware LiDAR-Inertial Odometry for Dynamic and Geometrically Degenerate Road Tunnels}

\author{Danshu Yan and Zhiguo Zhao%
\thanks{The authors are with the College of Automotive and Energy Engineering, Tongji University, Shanghai 201804, China (e-mail: 2311386@tongji.edu.cn; zhiguozhao@tongji.edu.cn). (Corresponding author: Zhiguo Zhao.)}}

\maketitle

\begin{abstract}
In GNSS-denied road tunnels, LiDAR-Inertial Odometry (LIO) faces high vehicle speeds, severe geometric degeneracy along the tunnel extension direction, and dense dynamic traffic, which often cause significant drift and altitude divergence in existing methods. To address these challenges, we propose \textbf{AA-LIO}, an axis-aware LIO system for dynamic and geometrically degenerate road tunnels. Built upon a bump-image-enhanced voxel map and its intensity extension, AA-LIO employs a lightweight online tunnel detector to activate an axis-aware branch upon entering a tunnel. Specifically, we first estimate a local circular-arc tunnel axis from a single scan using a trajectory-derived slope plane. Each scan is then projected along this curved axis onto a tunnel cross-section to filter dynamic traffic within a single frame. On the resulting static point cloud, geometric residuals are grouped into axial and non-axial subsets relative to the local axis and normalized under total-weight conservation, strengthening sparse static axial constraints. Finally, a 4-DoF gravity-preserving projection is integrated into a tightly-coupled factor graph to prevent degenerate LiDAR observations from perturbing roll and pitch, suppressing long-range altitude drift. We evaluate AA-LIO against nine state-of-the-art methods on 17 real-world road tunnel sequences from GEODE (3 sequences) and HK-MEMS (14 sequences). AA-LIO achieves the highest accuracy on all sequences, with 20.27--70.70~m 3D APE RMSE on GEODE, and 24.28~m mean 2D APE RMSE with 4.35--21.98~m altitude RMSE on HK-MEMS. Ablation and cross-tunnel experiments further validate the effectiveness and generalization of each module, while the full pipeline runs in real time on a CPU alone at 9.25~ms (GEODE) and 17.62~ms (HK-MEMS) per frame. The code is publicly available at \url{https://github.com/yandanshu/AA-LIO.git}.
\end{abstract}


\section{Introduction}
\begin{figure}[!t]
\centering
\includegraphics[width=\linewidth]{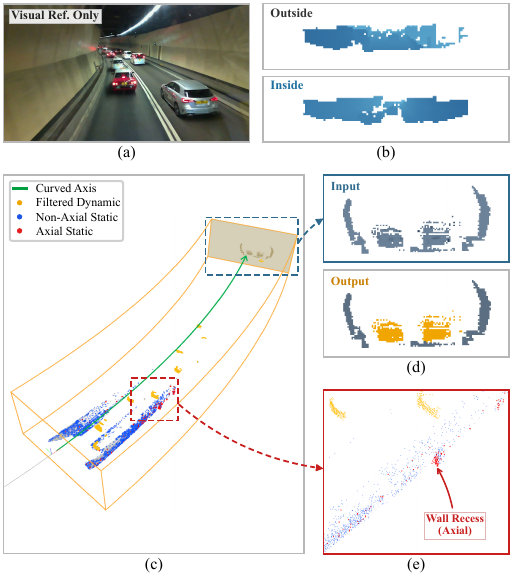}
\caption{Qualitative illustration of AA-LIO on a curved, traffic-dense road tunnel frame. (a)~Front-view camera image shown for visual reference only (not used as algorithm input). (b)~Range-image inputs for tunnel determination outside and inside the tunnel (Sec.~III-B). (c)~Estimated local circular-arc axis, curved projection volume, projected cross-section plane, filtered dynamic vehicles, and axial/non-axial static points (Sec.~III-C--III-E). (d)~Cross-section grid input and semantic segmentation output (Sec.~III-D). (e)~Close-up highlighting sparse axial static features at a wall recess.}
\label{fig:qualitative}
\end{figure}

In GNSS-denied road tunnels, LiDAR-Inertial Odometry (LIO) has become the mainstream localization approach~\cite{lio-sam,fast-lio2}, as LiDAR provides direct 3D geometric measurements regardless of lighting conditions and complements high-rate IMU priors. Nevertheless, real-world road tunnels present three concurrent challenges. First, \textbf{high speeds and long distances} reduce inter-frame overlap, amplify motion distortion, and lead to sustained error accumulation. Second, \textbf{severe geometric degeneracy along the tunnel axis} leaves repetitive side walls and road surfaces with scarce longitudinal constraints. Third, \textbf{dense dynamic traffic} injects erroneous motion constraints into scan registration and corrupts the static map, often causing severe drift or divergence.

Existing methods struggle to address these challenges simultaneously. When dense traffic coexists with geometric degeneracy, degeneracy-handling and high-resolution mapping approaches~\cite{zhang2016degeneracy,x-icp,dali-slam,ganz-lio,coin-lio,bievr-lio,coin-bievr} are misled by false constraints from moving vehicles, while sparse static wall details remain overwhelmed by repetitive non-axial points. Dynamic-point removal methods rely either on multi-frame pose alignment and repeated visibility~\cite{kim2020remove,qian2021rf,duberg2024dufomap,chen2021moving} or on ground-contact priors~\cite{lim2021erasor,dynamic-lio}, both of which degrade under high-speed narrow-FOV sensing and dense traffic occlusions. Moreover, in long degenerate tunnels, loosely-coupled architectures~\cite{bievr-lio,coin-bievr} lack inertial support during degenerate segments, whereas standard 6-DoF tightly-coupled estimators can inject degenerate LiDAR errors into roll and pitch, leading to pronounced altitude drift.

To address these limitations, we propose \textbf{AA-LIO}\footnote{The code is publicly available at \url{https://github.com/yandanshu/AA-LIO.git}.} (Axis-Aware LiDAR-Inertial Odometry). As illustrated in Fig.~\ref{fig:qualitative}, exploiting the tubular geometry of road tunnels, AA-LIO centers on an online-estimated local tunnel axis. Using this axis, it projects each scan onto a cross-section to remove dynamic traffic within a single frame, and groups static geometric residuals into axial and non-axial subsets to amplify sparse axial constraints. Built upon the bump-image-enhanced voxel map and its intensity extension~\cite{bievr-lio,coin-bievr}, AA-LIO further introduces a 4-DoF gravity-preserving projection in a tightly-coupled factor graph to suppress long-range altitude drift.

The main contributions of this letter are summarized as follows:
\begin{itemize}
    \item We propose an \textbf{online local circular-arc axis estimation and cross-section dynamic point filtering method} that exploits tubular tunnel geometry to remove dense dynamic traffic within a single scan while preserving static walls.
    \item We introduce an \textbf{axial-aware grouped weight normalization strategy} that separates axial and non-axial geometric residuals relative to the local tunnel axis, enhancing longitudinal observability under total-weight conservation.
    \item We formulate a \textbf{4-DoF gravity-preserving tightly-coupled factor-graph estimator} that prevents degenerate LiDAR residuals from perturbing roll and pitch, effectively suppressing long-range altitude drift.
    \item We evaluate AA-LIO against nine state-of-the-art methods on 17 real-world tunnel sequences from GEODE and HK-MEMS, together with ablation and cross-tunnel generalization studies, demonstrating superior accuracy, altitude stability, generalization, and real-time CPU-only performance.
\end{itemize}

\section{Related Work}

\subsection{LiDAR-Inertial Odometry in Degenerate Environments}
For geometrically degenerate environments such as tunnels, general-purpose methods largely rely on numerical degeneracy detection, direction identification, and directional compensation. Representative approaches include Hessian eigenvalue analysis~\cite{zhang2016degeneracy}, localizability-aware registration (X-ICP~\cite{x-icp}), and degeneracy-aware optimization or adaptive voxelization (DALI-SLAM~\cite{dali-slam}, GenZ-LIO~\cite{ganz-lio}). In traffic-dense road tunnels, however, spurious longitudinal constraints from moving vehicles can mislead purely numerical degeneracy analysis. A second line of work enriches map representations to capture subtle static cues. Examples include intensity-augmented range images (COIN-LIO~\cite{coin-lio}), bump-image-enhanced voxel maps (BIEVR-LIO~\cite{bievr-lio}), and direct 3D voxel intensity mapping (COIN-BIEVR~\cite{coin-bievr}). Even so, uniform point weighting leaves sparse wall details buried beneath repetitive wall and road returns, while dynamic traffic corrupts both registration and mapping. Finally, tunnel-specific methods that require pre-built facility maps~\cite{tunnel-facility} cannot operate in prior-free online odometry.

\subsection{Dynamic Object Removal in LiDAR Odometry}
Existing LiDAR dynamic removal methods fall into three categories. Multi-frame visibility and ray-casting methods (Removert~\cite{kim2020remove}, DUFOMap~\cite{duberg2024dufomap}, RF-LIO~\cite{qian2021rf}) detect changes across scans, while sequential learning approaches (LMNet~\cite{chen2021moving}) segment moving objects from range-image sequences. Both rely heavily on accurate pose alignment or repeated free-space views, which degrade at high speeds with narrow-FOV forward-facing MEMS LiDARs. The third category exploits ground segmentation or ground-contact priors (ERASOR~\cite{lim2021erasor}, Dynamic-LIO~\cite{dynamic-lio}). In dense multi-lane tunnel traffic, however, vehicles often occlude the road beneath them, causing missed detections.

\subsection{Coupling Strategies in LiDAR-Inertial Odometry}
Mainstream LIO systems adopt 6-DoF tightly-coupled filtering or factor-graph optimization. Notable examples include incremental smoothing (LIO-SAM~\cite{lio-sam}), iterated error-state Kalman filtering (FAST-LIO2~\cite{fast-lio2}, Faster-LIO~\cite{faster-lio}), and continuous-time motion correction (DLIO~\cite{dlio}). In long degenerate tunnels, however, 6-DoF tight coupling can inject spurious roll and pitch torques from degenerate LiDAR registration. These torques conflict with IMU gravity measurements and induce altitude drift. To keep inertial residuals from overpowering weak LiDAR cues, BIEVR-LIO~\cite{bievr-lio} and COIN-BIEVR~\cite{coin-bievr} adopt a loosely-coupled design: they solve poses via pure LiDAR registration, then optimize velocity, gravity, and biases in a fixed-pose sliding window. Yet under high speeds and heavy traffic occlusions, decoupling inertial constraints leaves registration unsupported during transient degeneracy and cannot correct LiDAR-induced tilt errors.

\section{Methodology}

\subsection{System Overview}

\begin{figure}[!t]
\centering
\includegraphics[width=0.95\linewidth]{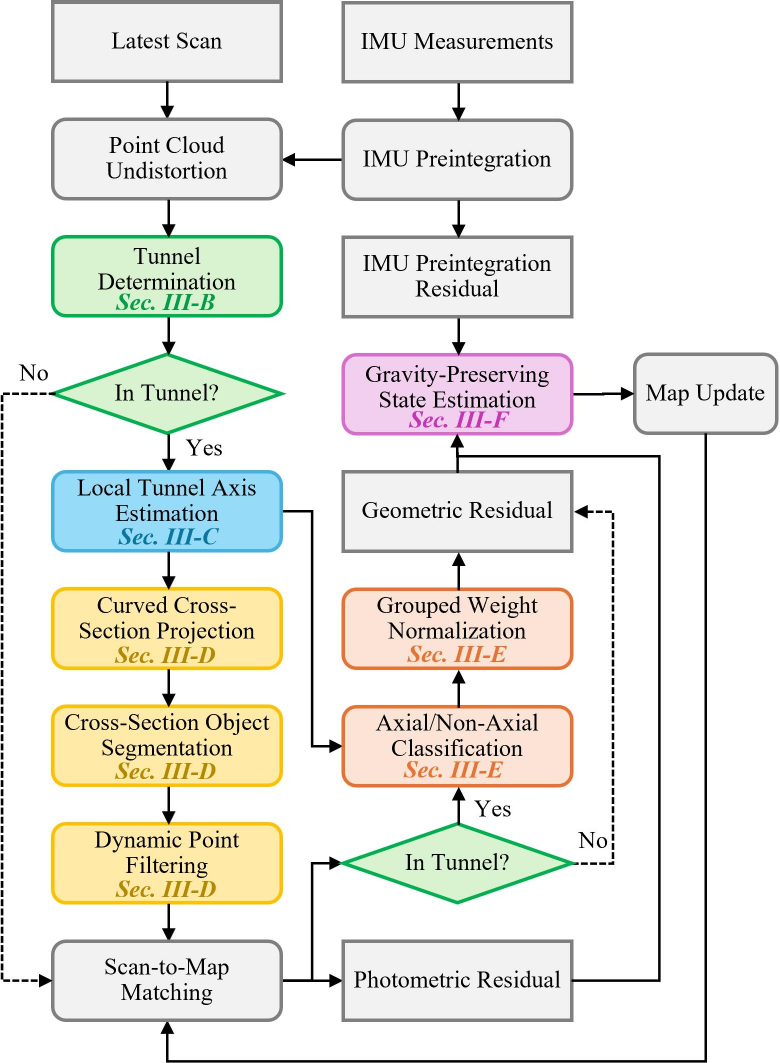}
\caption{System pipeline of AA-LIO. Colored blocks highlight the proposed axis-aware tunnel modules and the tightly-coupled state estimator with corresponding section indices.}
\label{fig:pipeline}
\end{figure}

Fig.~\ref{fig:pipeline} shows the architecture of AA-LIO. Built on the bump-image-enhanced voxel map and its intensity extension~\cite{bievr-lio,coin-bievr}, the system runs a unified tightly-coupled factor graph. For each scan, IMU preintegration first removes motion distortion, and an online tunnel detector (Sec.~III-B) monitors the scene state. Outside tunnels, AA-LIO performs standard geometric and photometric tightly-coupled odometry, and activates the axis-aware branch upon entering a tunnel.

Inside a tunnel, AA-LIO first estimates a local circular-arc axis from the current scan and a trajectory-derived slope plane (Sec.~III-C). Guided by this axis, it projects the scan onto a cross-section to segment and filter dynamic traffic (Sec.~III-D). After scan-to-map matching on the static points, it splits geometric residuals into axial and non-axial groups with weight-conserving normalization (Sec.~III-E) to strengthen sparse axial cues. Finally, a 4-DoF gravity-preserving projection updates the state in the tightly-coupled factor graph (Sec.~III-F), and static points are inserted into the voxel map. Throughout this paper, bold lowercase letters denote vectors and bold uppercase letters denote matrices. Superscripts $W$, $I$, $S$, and $C$ denote the world, IMU, local slope-plane, and voxel height-image frames, respectively.

\subsection{Tunnel Determination}
To avoid applying tunnel priors on open roads and to save computation, we use a lightweight online tunnel detector. For compatibility with both spinning and solid-state LiDARs, each deskewed scan is projected onto a $32 \times 256$ spherical grid ($360^\circ$ horizontal, $[-30^\circ, 30^\circ]$ vertical). The grid encodes two channels: binary occupancy ($1$ if occupied, $0$ otherwise) and log-normalized minimum range $\ln(1 + r_{\min}) / \ln(1 + r_{\max})$ ($0$ if empty, with maximum effective range $r_{\max}$). The logarithmic scaling preserves near-field enclosed wall contours. A four-layer CNN with global average pooling and a sigmoid output takes this image (Fig.~\ref{fig:qualitative}(b)) and predicts the tunnel probability $p_k \in [0, 1]$. During training, random cyclic azimuth shifts and range-scale augmentations improve generalization across tunnel widths.

To suppress single-frame jitter near tunnel portals, a dual-threshold hysteresis state machine filters $p_k$. The system enters tunnel mode when $p_k \ge \tau_{\text{in}}$ for $N_c$ consecutive frames, and exits when $p_k \le \tau_{\text{out}}$ for $N_c$ consecutive frames ($\tau_{\text{in}} = 0.7$, $\tau_{\text{out}} = 0.3$, $N_c = 10$).

\subsection{Local Tunnel Axis Estimation}
\begin{figure}[!t]
\centering
\includegraphics[width=\linewidth]{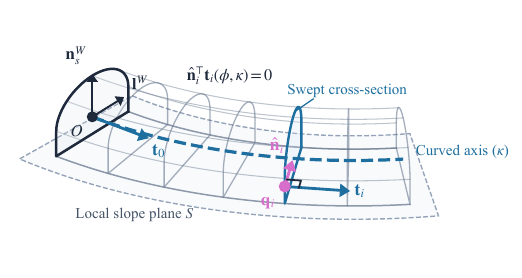}
\caption{Geometric illustration of local tunnel axis estimation. A road tunnel is modeled as an orthogonal cross-section swept along a circular-arc axis of curvature $\kappa$ in the local slope plane $S$, such that static wall normals $\hat{\bm{n}}_i$ are orthogonal to the local axis tangent $\bm{t}_i(\phi, \kappa)$.}
\label{fig:axis_geom}
\end{figure}

Geometrically, a road tunnel is well approximated as a tubular surface swept by an orthogonal cross-section along an axis~\cite{puente2016semi,kang2014continuous} (Fig.~\ref{fig:axis_geom}). Static wall normals are thus everywhere orthogonal to the local axis. In practice, however, limited vertical FOV and traffic occlusions leave ceilings and road surfaces sparsely observed, whereas side walls remain clearly visible. Consequently, the pitch component of a 3D axis is under-constrained. We address this by extracting a local slope plane from the recent trajectory, reducing axis estimation to a well-conditioned 2D problem.

Let $\gamma$ be the median slope between horizontal distance and elevation change over a recent trajectory window, $\bm{h}^W$ be the recent horizontal unit heading, and $\bm{e}_z^W = (0, 0, 1)^\top$ be the world vertical axis. The local slope-plane normal $\bm{n}_s^W$ is computed as
\begin{equation}
\begin{aligned}
    \bm{f}^W &= \frac{\bm{h}^W + \gamma \bm{e}_z^W}{\|\bm{h}^W + \gamma \bm{e}_z^W\|}, \quad
    \bm{l}_s^W = \frac{\bm{e}_z^W \times \bm{h}^W}{\|\bm{e}_z^W \times \bm{h}^W\|}, \\
    \bm{n}_s^W &= \frac{\bm{f}^W \times \bm{l}_s^W}{\|\bm{f}^W \times \bm{l}_s^W\|}.
\end{aligned}
\end{equation}
We anchor a right-handed local slope frame $S$ at the LiDAR center. Its $z_S$-axis is $\bm{n}_s^W$, its $x_S$-axis is the unit projection of the sensor forward direction onto the slope plane, and $y_S = z_S \times x_S$.

Wall-axis orthogonality depends only on local tangent direction and curvature, not on lateral position within the cross-section. We therefore model the local axis as a circular arc passing through the origin of the $xy$-plane of $S$. It is parameterized by the origin tangent angle $\phi$ and horizontal curvature $\kappa$ ($\kappa = 0$ for straight tunnels; $\kappa \neq 0$ for curves), with origin unit tangent $\bm{t}_0 = (\cos\phi, \sin\phi)^\top$. After uniform cylindrical-grid downsampling in $S$, neighborhood PCA estimates point normals, keeping only side-wall candidates with predominantly horizontal normals. Let $\bm{q}_i, \hat{\bm{n}}_i \in \mathbb{R}^2$ denote the $xy$-plane projections of the $i$-th candidate and its normal. The local unit tangent at $\bm{q}_i$ is
\begin{equation}
    \bm{t}_i(\phi, \kappa) = \frac{\bm{t}_0 + \kappa \bm{J} \bm{q}_i}{\|\bm{t}_0 + \kappa \bm{J} \bm{q}_i\|}, \quad
    \bm{J} = \begin{bmatrix} 0 & -1 \\ 1 & 0 \end{bmatrix},
\end{equation}
where $\bm{J}$ is the $90^\circ$ counterclockwise rotation matrix. Enforcing orthogonality yields the residual and Huber-robust nonlinear least-squares objective
\begin{equation}
    r_i = \hat{\bm{n}}_i^\top \bm{t}_i(\phi, \kappa), \quad
    (\hat{\phi}, \hat{\kappa}) = \arg\min_{\phi, \kappa} \sum_{i} \rho_H(r_i^2),
\end{equation}
where the Huber kernel $\rho_H(\cdot)$ rejects outliers from vehicles and wall fixtures. Transforming $(\cos\hat{\phi}, \sin\hat{\phi}, 0)^\top$ back to the world frame gives the local axial unit vector $\bm{a}_0^W$ and curvature $\hat{\kappa}$ (Fig.~\ref{fig:qualitative}(c)).

\subsection{Cross-Section Dynamic Point Filtering}
Road tunnels are highly structured enclosed spaces. Projecting a 3D scan along the local axis collapses static walls into a crisp outer contour, while moving vehicles form isolated blobs inside the tunnel clearance. Crucially, this separation holds even when dense traffic occludes the road beneath vehicles.

Using $\bm{a}_0^W$ and $\hat{\kappa}$ from Sec.~III-C, we form an orthonormal cross-section basis at the LiDAR center $\bm{o}^W$:
\begin{equation}
    \bm{v}^W = \frac{\bm{e}_z^W - (\bm{e}_z^{W\top}\bm{a}_0^W)\bm{a}_0^W}{\|\bm{e}_z^W - (\bm{e}_z^{W\top}\bm{a}_0^W)\bm{a}_0^W\|}, \quad
    \bm{l}^W = \bm{a}_0^W \times \bm{v}^W.
\end{equation}
Here, $\bm{v}^W$ is the unit projection of the vertical axis onto the cross-section, and $\bm{l}^W$ is the lateral unit vector. For each point $\bm{p}_i^W$, its local coordinates are
\begin{equation}
\begin{aligned}
    s_i &= (\bm{p}_i^W - \bm{o}^W)^\top \bm{a}_0^W, \quad
    u_{0,i} = (\bm{p}_i^W - \bm{o}^W)^\top \bm{l}^W, \\
    v_i &= (\bm{p}_i^W - \bm{o}^W)^\top \bm{v}^W.
\end{aligned}
\end{equation}
On curved tunnels, straight projection shifts distant walls inward, causing them to overlap with vehicles. We avoid this by projecting along the circular arc of curvature $\hat{\kappa}$, obtaining the analytical lateral coordinate
\begin{equation}
    u_i = \frac{2 u_{0,i} + \hat{\kappa}(u_{0,i}^2 + s_i^2)}{\sqrt{(1 + \hat{\kappa} u_{0,i})^2 + (\hat{\kappa} s_i)^2} + 1}.
\end{equation}
As $\hat{\kappa} \to 0$, this expression smoothly reduces to $u_i = u_{0,i}$ for straight tunnels. We rasterize $(u_i, v_i)$ into a $128 \times 256$ three-channel grid at 0.1~m resolution, encoding binary occupancy, mean normalized intensity, and normalized vertical coordinate. A lightweight YOLO26~\cite{yolo26} network segments dynamic foreground masks (Fig.~\ref{fig:qualitative}(d)). All 3D points falling inside these masks are discarded (Fig.~\ref{fig:qualitative}(c)), yielding a clean static point cloud.

\subsection{Axial-Aware Grouped Weight Normalization}
In the bump-image-enhanced voxel map, each voxel stores a local height image on its dominant plane~\cite{bievr-lio}. After dynamic filtering and scan-to-map matching, we compute the world-frame surface unit normal from the height-image gradient $(\partial_x h_i, \partial_y h_i)$ at the matched pixel of static point $\bm{p}_i^W$:
\begin{equation}
    \hat{\bm{n}}_i^C = \frac{(-\partial_x h_i,\, -\partial_y h_i,\, 1)^\top}{\sqrt{(\partial_x h_i)^2 + (\partial_y h_i)^2 + 1}}, \quad
    \hat{\bm{n}}_i^W = \bm{R}_C^\top \hat{\bm{n}}_i^C,
\end{equation}
where $\bm{R}_C$ rotates from the world frame to the height-image frame $C$. Given $(\bm{a}_0^W, \hat{\kappa})$ and $(s_i, u_{0,i})$, the local unit tunnel axis at $\bm{p}_i^W$ is
\begin{equation}
    \hat{\bm{a}}_i^W = \frac{(1 + \hat{\kappa} u_{0,i}) \bm{a}_0^W - \hat{\kappa} s_i \bm{l}^W}{\sqrt{(1 + \hat{\kappa} u_{0,i})^2 + (\hat{\kappa} s_i)^2}}.
\end{equation}
Static features that provide longitudinal observability---such as wall recesses, maintenance niches, and cable trays---are scarce in road tunnels. Under uniform weighting, abundant side-wall and road points easily overwhelm them. We therefore classify each geometric residual into an axial group $\mathcal{A}_k$ or a non-axial group $\mathcal{N}_k$ using $|\hat{\bm{n}}_i^{W\top} \hat{\bm{a}}_i^W| > \cos\theta_{\text{th}}$ ($\theta_{\text{th}} = 60^\circ$; Fig.~\ref{fig:qualitative}(c), (e)). Prior dynamic removal ensures that vehicle front and rear surfaces are not misclassified as axial cues. Let $n_A$ and $n_N$ be the group sizes ($N = n_A + n_N$) and $w_{\text{geo}}$ be the total geometric weight. Each group receives half of $w_{\text{geo}}$, shared evenly among its members:
\begin{equation}
    w_{\text{geo},A,i} = \frac{w_{\text{geo}}}{2 n_A}, \quad
    w_{\text{geo},N,j} = \frac{w_{\text{geo}}}{2 n_N} \quad (n_A \ge n_{\min}).
\end{equation}
If $n_A < n_{\min}$ ($n_{\min} = 20$), axial cues are deemed unreliable and all weights revert to $w_{\text{geo}} / N$, conserving the total weight.

\subsection{Gravity-Preserving Tightly-Coupled State Estimation}
At frame $k$, the state is $\bm{x}_k = (\bm{X}_k, \bm{v}_k, \bm{b}_{a,k}, \bm{b}_{g,k})$. Here, $\bm{X}_k = (\bm{R}_k, \bm{p}_k) \in SE(3)$ and $\bm{v}_k \in \mathbb{R}^3$ are the IMU pose and velocity in the world frame, while $\bm{b}_{a,k}, \bm{b}_{g,k} \in \mathbb{R}^3$ are the accelerometer and gyroscope biases. We incrementally solve the tightly-coupled factor graph via iSAM2:
\begin{equation}
    \min_{\mathcal{X}} \left( E_{\text{prior}} + \sum_k E_k^{\text{imu}} + \sum_k E_k^{L} \right),
\end{equation}
where $E_k^{\text{imu}}$ is built from on-manifold preintegration~\cite{forster2017on}.

Each static point $\bm{p}_i^I$ maps to the voxel image frame via $\bm{p}_i^W = \bm{R}_k \bm{p}_i^I + \bm{p}_k$ and $\bm{p}_i^C = \bm{R}_C \bm{p}_i^W + \bm{t}_C$. Its pixel coordinates are $(u_i^C, v_i^C) = (p_{i,x}^C / d_{\text{px}},\, p_{i,y}^C / d_{\text{px}})$, where $d_{\text{px}}$ is the voxel image resolution. Following~\cite{bievr-lio,coin-bievr}, the geometric and photometric residuals are
\begin{equation}
    r_i^{\text{geo}} = p_{i,z}^C - \bm{I}_H(u_i^C, v_i^C), \quad
    r_i^{\text{pho}} = \mathcal{I}_i - \bm{I}_P(u_i^C, v_i^C),
\end{equation}
where $\bm{I}_H$ and $\bm{I}_P$ are the voxel height and intensity images, and $\mathcal{I}_i$ is the filtered reflectivity. Applying the axial-aware grouped weights yields the raw LiDAR objective:
\begin{equation}
\begin{aligned}
    \bar{E}_k^{L} ={}& \frac{1}{2}\sum_{i \in \mathcal{A}_k} w_{\text{geo},A,i}\,\rho(r_i^{\text{geo}}) \\
    &+ \frac{1}{2}\sum_{j \in \mathcal{N}_k} w_{\text{geo},N,j}\,\rho(r_j^{\text{geo}}) \\
    &+ \frac{1}{2}\sum_{l \in \mathcal{P}_k} w_{\text{pho},l}\,\rho(r_l^{\text{pho}}),
\end{aligned}
\end{equation}
where $\mathcal{P}_k$ is the set of photometric correspondences, $w_{\text{pho},l}$ is the photometric weight, and $\rho(\cdot)$ is a robust kernel.

In long degenerate tunnels, 6-DoF LiDAR residuals can introduce spurious roll and pitch torques, conflicting with IMU gravity observations and inducing altitude drift. We therefore linearize $\bar{E}_k^{L}$ at $\hat{\bm{X}}_k$ into its 6-DoF Gauss--Newton form $(\bm{H}_k^L, \bm{g}_k^L)$ and project it onto a 4-DoF gravity-preserving subspace. Let $\hat{\bm{g}}^W$ be the fixed unit gravity direction estimated during initialization, and $\bm{g}_I = \hat{\bm{R}}_k^\top \hat{\bm{g}}^W$ be its body-frame vector. We define the projection operator as
\begin{equation}
\begin{aligned}
    \bm{P}_k &= \begin{bmatrix} \bm{g}_I & \bm{0}_{3\times 3} \\ \bm{0}_{3\times 1} & \bm{I}_3 \end{bmatrix} \in \mathbb{R}^{6\times 4}, \\
    \bm{\Pi}_k &= \bm{P}_k \bm{P}_k^\top = \begin{bmatrix} \bm{g}_I \bm{g}_I^\top & \bm{0}_{3\times 3} \\ \bm{0}_{3\times 3} & \bm{I}_3 \end{bmatrix}.
\end{aligned}
\end{equation}
The projected quadratic LiDAR factor is
\begin{equation}
\begin{aligned}
    E_k^L(\delta\bm{\xi}_k) &= \frac{1}{2}\,\delta\bm{\xi}_k^\top \tilde{\bm{H}}_k^L \delta\bm{\xi}_k + (\tilde{\bm{g}}_k^L)^\top \delta\bm{\xi}_k, \\
    \tilde{\bm{H}}_k^L &= \bm{\Pi}_k \bm{H}_k^L \bm{\Pi}_k, \quad
    \tilde{\bm{g}}_k^L = \bm{\Pi}_k \bm{g}_k^L,
\end{aligned}
\end{equation}
where $\delta\bm{\xi}_k \in \mathbb{R}^6$ is the tangent-space increment. Because the column space of $\bm{P}_k$ spans only yaw about the gravity axis and 3D translation, LiDAR residuals apply strictly zero torque to roll and pitch. IMU preintegration and the fixed gravity reference thus stably constrain tilt, suppressing long-range altitude drift.

\section{Experiments}

\begin{table*}[!t]
\centering
\renewcommand{\arraystretch}{1.08}
\setlength{\tabcolsep}{3pt}
\caption{3D APE RMSE (m) / Altitude RMSE (m) on GEODE sequences.}
\label{tab:geode_rmse}
\resizebox{\linewidth}{!}{
\begin{tabular}{lcccccccccc}
\toprule
Seq & LIO-SAM & FAST-LIO2 & Faster-LIO & DLIO & COIN-LIO & Dynamic-LIO & BIEVR-LIO & DALI-SLAM & GenZ-LIO & AA-LIO (Ours) \\
\midrule
01 & 737.22\,/\,337.50 & $\times$\,/\,624.29 & 799.99\,/\,\underline{5.57} & \underline{376.25}\,/\,29.72 & 848.67\,/\,34.12 & $\times$\,/\,\phantom{00}$\times$\phantom{00} & 503.89\,/\,20.48 & 635.91\,/\,\phantom{0}8.85 & 832.26\,/\,\phantom{0}9.68 & $\bm{20.27}$\,/\,$\bm{1.80}$ \\
02 & \phantom{00}$\times$\phantom{00}\,/\,255.12 & $\times$\,/\,\phantom{00}\underline{6.92} & \phantom{00}$\times$\phantom{00}\,/\,\phantom{0}$\times$\phantom{0} & 458.70\,/\,21.03 & 825.16\,/\,34.33 & $\times$\,/\,956.58 & 736.00\,/\,14.56 & \underline{409.21}\,/\,10.42 & 803.69\,/\,22.53 & $\bm{51.64}$\,/\,$\bm{1.53}$ \\
03 & \phantom{00}$\times$\phantom{00}\,/\,181.88 & $\times$\,/\,\phantom{00}\underline{4.79} & \phantom{00}$\times$\phantom{00}\,/\,\phantom{0}$\times$\phantom{0} & 278.80\,/\,29.02 & 230.52\,/\,26.71 & $\times$\,/\,183.29 & \phantom{00}$\times$\phantom{00}\,/\,\phantom{0}$\times$\phantom{00} & \phantom{00}$\times$\phantom{00}\,/\,\phantom{0}6.69 & \underline{159.71}\,/\,23.03 & $\bm{70.70}$\,/\,$\bm{1.38}$ \\
\bottomrule
\end{tabular}}
\\[2pt]\footnotesize{``$\times$'' indicates divergence ($>$1000~m).}
\end{table*}

\begin{table*}[!t]
\centering
\renewcommand{\arraystretch}{1.08}
\setlength{\tabcolsep}{3pt}
\caption{2D APE RMSE (m) / Altitude RMSE (m) on HK-MEMS sequences.}
\label{tab:hk-mems_rmse}
\resizebox{\linewidth}{!}{
\begin{tabular}{lcccccccccc}
\toprule
Seq & LIO-SAM & FAST-LIO2 & Faster-LIO & DLIO & COIN-LIO & Dynamic-LIO & BIEVR-LIO & DALI-SLAM & GenZ-LIO & AA-LIO (Ours) \\
\midrule
AT1 & 286.94\,/\,116.39 & 275.48\,/\,\phantom{0}34.80 & 276.71\,/\,63.28 & \phantom{00}$\times$\phantom{00}\,/\,854.28 & \phantom{00}$\times$\phantom{00}\,/\,\phantom{00}$\times$\phantom{00} & \phantom{00}$\times$\phantom{00}\,/\,\phantom{00}$\times$\phantom{00} & 272.22\,/\,\phantom{00}$\bm{2.90}$ & 287.67\,/\,\phantom{0}35.78 & \underline{265.82}\,/\,41.30 & $\bm{25.55}$\,/\,\underline{11.05} \\
\addlinespace[2pt]
CT1 & \phantom{00}$\times$\phantom{00}\,/\,\phantom{00}--\phantom{00.} & \phantom{00}$\times$\phantom{00}\,/\,\phantom{00}--\phantom{00.} & \phantom{00}$\times$\phantom{00}\,/\,\phantom{0}--\phantom{00.} & \underline{556.74}\,/\,\phantom{00}--\phantom{00.} & \phantom{00}$\times$\phantom{00}\,/\,\phantom{00}--\phantom{00.} & \phantom{00}$\times$\phantom{00}\,/\,\phantom{00}--\phantom{00.} & \phantom{00}$\times$\phantom{00}\,/\,\phantom{00}--\phantom{00.} & 612.68\,/\,\phantom{00}--\phantom{00.} & \phantom{00}$\times$\phantom{00}\,/\,\phantom{0}--\phantom{00.} & $\bm{36.10}$\,/\,\phantom{0}--\phantom{00.} \\
CT2 & 640.87\,/\,101.48 & \phantom{00}$\times$\phantom{00}\,/\,\phantom{00}$\times$\phantom{00} & \phantom{00}$\times$\phantom{00}\,/\,\phantom{0}$\times$\phantom{00} & 549.85\,/\,\phantom{0}30.05 & \phantom{00}$\times$\phantom{00}\,/\,\phantom{00}$\times$\phantom{00} & \phantom{00}$\times$\phantom{00}\,/\,\phantom{00}$\times$\phantom{00} & \underline{219.26}\,/\,783.01 & 590.46\,/\,\phantom{00}$\bm{7.91}$ & \phantom{00}$\times$\phantom{00}\,/\,\phantom{0}$\times$\phantom{00} & $\bm{64.01}$\,/\,\underline{19.52} \\
CT3 & 533.95\,/\,601.87 & \phantom{00}$\times$\phantom{00}\,/\,\phantom{00}$\times$\phantom{00} & \phantom{00}$\times$\phantom{00}\,/\,\phantom{0}$\times$\phantom{00} & \phantom{00}$\times$\phantom{00}\,/\,\phantom{00}$\times$\phantom{00} & \phantom{00}$\times$\phantom{00}\,/\,\phantom{00}$\times$\phantom{00} & \phantom{00}$\times$\phantom{00}\,/\,\phantom{00}$\times$\phantom{00} & \phantom{0}\underline{21.27}\,/\,\phantom{0}61.35 & 636.83\,/\,\phantom{0}\underline{36.65} & \phantom{00}$\times$\phantom{00}\,/\,\phantom{0}$\times$\phantom{00} & $\bm{12.54}$\,/\,$\bm{10.72}$ \\
\addlinespace[2pt]
ET1 & \phantom{00}$\times$\phantom{00}\,/\,463.58 & \phantom{00}$\times$\phantom{00}\,/\,\phantom{00}$\times$\phantom{00} & \phantom{00}$\times$\phantom{00}\,/\,\phantom{0}$\times$\phantom{00} & 204.36\,/\,\phantom{0}\underline{73.57} & 238.97\,/\,128.82 & \phantom{0}\underline{75.53}\,/\,140.04 & 155.33\,/\,502.83 & 185.22\,/\,124.44 & \phantom{00}$\times$\phantom{00}\,/\,\phantom{0}$\times$\phantom{00} & $\bm{33.30}$\,/\,$\bm{21.98}$ \\
ET2 & 181.30\,/\,398.15 & 266.11\,/\,142.19 & \phantom{00}$\times$\phantom{00}\,/\,\phantom{0}$\times$\phantom{00} & 711.93\,/\,\phantom{00}$\times$\phantom{00} & 319.44\,/\,\phantom{0}79.81 & \phantom{00}$\times$\phantom{00}\,/\,\phantom{00}$\times$\phantom{00} & \phantom{0}\underline{94.57}\,/\,431.74 & 313.37\,/\,\phantom{0}\underline{54.26} & \phantom{00}$\times$\phantom{00}\,/\,\phantom{0}$\times$\phantom{00} & $\bm{18.93}$\,/\,$\bm{19.34}$ \\
ET3 & \phantom{00}$\times$\phantom{00}\,/\,604.92 & \phantom{00}$\times$\phantom{00}\,/\,\phantom{00}$\times$\phantom{00} & \phantom{00}$\times$\phantom{00}\,/\,\phantom{0}$\times$\phantom{00} & 384.15\,/\,\underline{220.44} & \phantom{00}$\times$\phantom{00}\,/\,\phantom{00}$\times$\phantom{00} & \phantom{00}$\times$\phantom{00}\,/\,\phantom{00}$\times$\phantom{00} & \underline{118.56}\,/\,\phantom{00}$\times$\phantom{00} & 286.78\,/\,\phantom{00}$\times$\phantom{00} & \phantom{00}$\times$\phantom{00}\,/\,\phantom{0}$\times$\phantom{00} & $\bm{73.44}$\,/\,$\bm{14.09}$ \\
ET4 & 259.10\,/\,563.76 & \phantom{00}$\times$\phantom{00}\,/\,\phantom{00}$\times$\phantom{00} & \phantom{00}$\times$\phantom{00}\,/\,\phantom{0}$\times$\phantom{00} & 359.24\,/\,\phantom{0}85.94 & \phantom{00}$\times$\phantom{00}\,/\,\phantom{00}$\times$\phantom{00} & \phantom{00}$\times$\phantom{00}\,/\,\phantom{00}$\times$\phantom{00} & \underline{114.81}\,/\,\phantom{0}73.31 & 327.24\,/\,\phantom{0}\underline{56.52} & \phantom{00}$\times$\phantom{00}\,/\,\phantom{0}$\times$\phantom{00} & $\bm{14.31}$\,/\,\phantom{0}$\bm{6.54}$ \\
\addlinespace[2pt]
HT1 & 275.50\,/\,540.41 & \underline{222.65}\,/\,111.73 & \phantom{00}$\times$\phantom{00}\,/\,\phantom{0}$\times$\phantom{00} & 246.06\,/\,\phantom{0}82.34 & 233.47\,/\,112.75 & 249.59\,/\,\phantom{0}88.18 & \phantom{00}$\times$\phantom{00}\,/\,\phantom{00}$\times$\phantom{00} & 274.28\,/\,\phantom{0}\underline{54.59} & 307.15\,/\,84.95 & $\bm{15.65}$\,/\,$\bm{21.49}$ \\
HT2 & 258.33\,/\,\phantom{00}--\phantom{00.} & 236.82\,/\,\phantom{00}--\phantom{00.} & \phantom{00}$\times$\phantom{00}\,/\,\phantom{0}--\phantom{00.} & 253.57\,/\,\phantom{00}--\phantom{00.} & \underline{233.27}\,/\,\phantom{00}--\phantom{00.} & $\dagger$ & \phantom{00}$\times$\phantom{00}\,/\,\phantom{00}--\phantom{00.} & 237.11\,/\,\phantom{00}--\phantom{00.} & 278.60\,/\,\phantom{0}--\phantom{00.} & $\bm{18.07}$\,/\,\phantom{0}--\phantom{00.} \\
HT3 & \underline{179.01}\,/\,379.32 & 386.88\,/\,\phantom{0}30.45 & 399.16\,/\,36.10 & 250.34\,/\,\phantom{0}97.30 & 335.37\,/\,\phantom{0}77.25 & $\dagger$ & 250.19\,/\,\phantom{0}36.85 & 341.05\,/\,\phantom{0}\underline{24.78} & 401.79\,/\,49.85 & \phantom{0}$\bm{8.85}$\,/\,\phantom{0}$\bm{4.35}$ \\
\addlinespace[2pt]
WT1 & 215.65\,/\,\phantom{00}--\phantom{00.} & \phantom{00}$\times$\phantom{00}\,/\,\phantom{00}--\phantom{00.} & \phantom{00}$\times$\phantom{00}\,/\,\phantom{0}--\phantom{00.} & 206.43\,/\,\phantom{00}--\phantom{00.} & \phantom{00}$\times$\phantom{00}\,/\,\phantom{00}--\phantom{00.} & 192.69\,/\,\phantom{00}--\phantom{00.} & \phantom{00}$\times$\phantom{00}\,/\,\phantom{00}--\phantom{00.} & \underline{155.08}\,/\,\phantom{00}--\phantom{00.} & \phantom{00}$\times$\phantom{00}\,/\,\phantom{0}--\phantom{00.} & \phantom{0}$\bm{4.88}$\,/\,\phantom{0}--\phantom{00.} \\
WT2 & \phantom{00}$\times$\phantom{00}\,/\,256.45 & 833.11\,/\,\phantom{00}$\times$\phantom{00} & \phantom{00}$\times$\phantom{00}\,/\,\phantom{0}$\times$\phantom{00} & 191.55\,/\,\phantom{0}\underline{55.78} & \phantom{00}$\times$\phantom{00}\,/\,\phantom{00}$\times$\phantom{00} & \phantom{00}$\times$\phantom{00}\,/\,\phantom{00}$\times$\phantom{00} & \phantom{0}\underline{12.24}\,/\,261.95 & 138.58\,/\,\phantom{0}68.53 & \phantom{00}$\times$\phantom{00}\,/\,\phantom{0}$\times$\phantom{00} & \phantom{0}$\bm{4.41}$\,/\,$\bm{10.79}$ \\
WT3 & 295.31\,/\,367.45 & \phantom{00}$\times$\phantom{00}\,/\,\phantom{00}$\times$\phantom{00} & \phantom{00}$\times$\phantom{00}\,/\,\phantom{0}$\times$\phantom{00} & 199.28\,/\,149.30 & \phantom{00}$\times$\phantom{00}\,/\,\phantom{00}$\times$\phantom{00} & \phantom{00}$\times$\phantom{00}\,/\,\phantom{00}$\times$\phantom{00} & \phantom{00}$\times$\phantom{00}\,/\,\phantom{00}$\times$\phantom{00} & \underline{178.37}\,/\,\phantom{0}\underline{45.80} & \phantom{00}$\times$\phantom{00}\,/\,\phantom{0}$\times$\phantom{00} & \phantom{0}$\bm{9.82}$\,/\,\phantom{0}$\bm{6.20}$ \\
\bottomrule
\end{tabular}}
\\[2pt]\footnotesize{``$\times$'' indicates divergence ($>$1000~m); ``--'' indicates unavailable barometer altitude reference; ``$\dagger$'' indicates IMU initialization failure.}
\end{table*}

\subsection{Experimental Setup}
We evaluate AA-LIO on two public road tunnel datasets. \textbf{GEODE (Urban Tunnel)}~\cite{geode} contains 3 urban tunnel sequences (\texttt{01}--\texttt{03}, total length $\approx$14.3~km) recorded with a Velodyne VLP-16 LiDAR (10~Hz, $360^\circ \times 30^\circ$ FOV) and an Xsens MTi-30 IMU (100~Hz). Using GNSS-RTK/INS as ground truth, we evaluate 3D APE RMSE (m) and Altitude RMSE (m). \textbf{HK-MEMS (Tunnel)}~\cite{hk-mems} contains 14 bus tunnel sequences in Hong Kong, covering a mountain tunnel (\texttt{AT1}) and four undersea tunnels (\texttt{CT1}--\texttt{CT3}, \texttt{ET1}--\texttt{ET4}, \texttt{HT1}--\texttt{HT3}, and \texttt{WT1}--\texttt{WT3}). Recorded with a narrow-FOV solid-state MEMS LiDAR (RoboSense M1, 10~Hz, $120^\circ \times 25^\circ$ FOV) and an Xsens MTi-30 IMU, these sequences combine dense traffic, long-range degeneracy, and 20--30~m elevation changes. We evaluate 2D APE RMSE (m) and Altitude RMSE (m) against the lane-level 2D reference ($\approx$2~m accuracy) and smoothed barometer altitude; sequences \texttt{CT1}, \texttt{HT2}, and \texttt{WT1} lack valid barometer readings and are marked ``--''.

\begin{figure*}[!t]
\centering
\includegraphics[width=\linewidth]{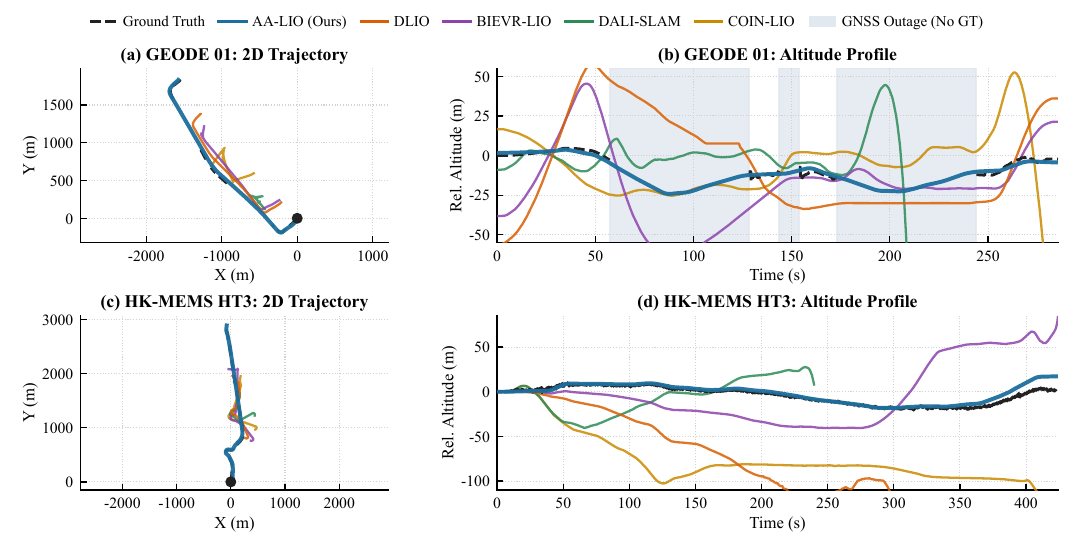}
\caption{2D trajectory and altitude profile comparisons against representative baselines on two challenging sequences: (a)--(b)~\texttt{GEODE 01} (shaded regions mark GNSS outage intervals without RTK ground truth) and (c)--(d)~\texttt{HK-MEMS HT3}.}
\label{fig:baseline_comp}
\end{figure*}

We compare AA-LIO against nine state-of-the-art baselines: LIO-SAM~\cite{lio-sam}, FAST-LIO2~\cite{fast-lio2}, Faster-LIO~\cite{faster-lio}, DLIO~\cite{dlio}, COIN-LIO~\cite{coin-lio}, Dynamic-LIO~\cite{dynamic-lio}, BIEVR-LIO~\cite{bievr-lio}, DALI-SLAM~\cite{dali-slam}, and GenZ-LIO~\cite{ganz-lio}. All methods use identical extrinsics, range limits (2--100~m on GEODE; 3--150~m on HK-MEMS), and IMU noise parameters on the same AMD Ryzen 9 7945HX CPU. The entire AA-LIO pipeline, including both lightweight ONNX networks, runs strictly on the CPU without GPU acceleration. All tunnel-branch hyperparameters ($\tau_{\text{in}} = 0.7$, $\tau_{\text{out}} = 0.3$, $N_c = 10$, $\theta_{\text{th}} = 60^\circ$, and $n_{\min} = 20$) remain fixed across all 17 sequences without per-sequence tuning. For cross-tunnel evaluation (Sec.~IV-D), datasets are split strictly by physical tunnel entity to prevent data leakage.

\subsection{Localization Accuracy}
Tables~\ref{tab:geode_rmse} and~\ref{tab:hk-mems_rmse} summarize the quantitative results across all 17 sequences. On GEODE (Table~\ref{tab:geode_rmse}), AA-LIO ranks first on all three sequences in both 3D APE RMSE (20.27--70.70~m, a 55.7\%--94.6\% reduction over the second-best baseline) and Altitude RMSE (1.38--1.80~m), whereas most baselines suffer severe drift or divergence. As illustrated on \texttt{GEODE 01} in Fig.~\ref{fig:baseline_comp}(a)--(b), competing methods stall longitudinally inside the tunnel and exhibit tens of meters of altitude oscillation, while AA-LIO traverses the full 2.94~km corridor and stays closely aligned with the valid RTK altitude segments across GNSS outages.

\begin{figure*}[!t]
\centering
\includegraphics[width=\linewidth]{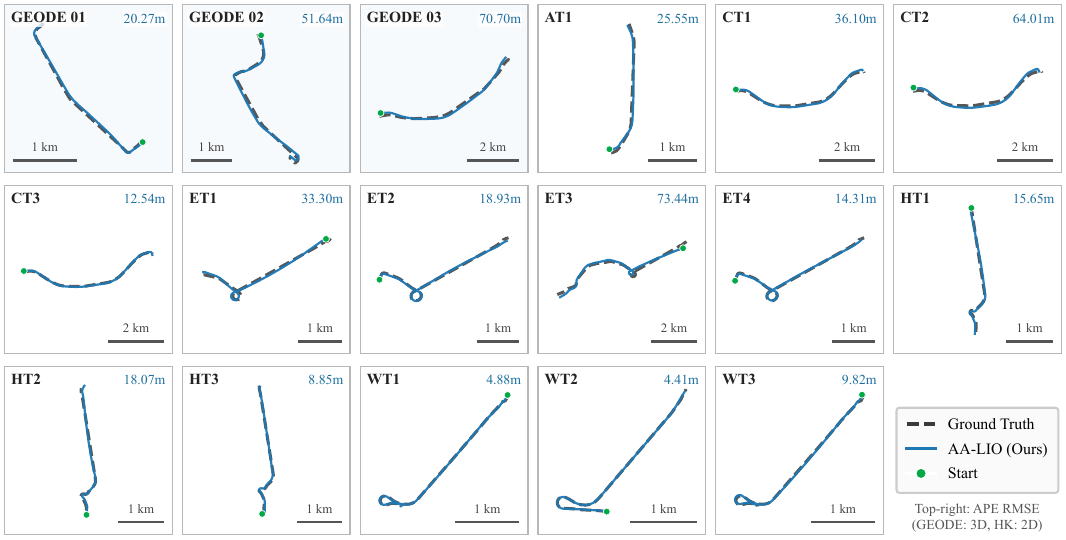}
\caption{2D trajectory comparison between AA-LIO (Ours) and ground truth across all 17 tunnel sequences from GEODE (top-left three panels) and HK-MEMS.}
\label{fig:trajectories}
\end{figure*}

On the more challenging HK-MEMS dataset (Table~\ref{tab:hk-mems_rmse}), the narrow-FOV MEMS LiDAR, dense traffic, and undersea grades cause most baselines to drift heavily or diverge. AA-LIO achieves the lowest 2D APE RMSE on all 14 sequences (4.41--73.44~m, mean 24.28~m). Among the 11 sequences with valid barometer reference, AA-LIO ranks first on 9 and second on 2, keeping Altitude RMSE within 4.35--21.98~m (although BIEVR-LIO on \texttt{AT1} and DALI-SLAM on \texttt{CT2} obtain lower altitude errors, their 2D APEs reach 272.22~m and 590.46~m, respectively). On \texttt{HK-MEMS HT3} (Fig.~\ref{fig:baseline_comp}(c)--(d)), baseline trajectories collapse mid-tunnel and diverge in altitude under pitch drift, whereas the 4-DoF gravity-preserving factor enables AA-LIO to track both the horizontal route and the undersea elevation profile closely. Extending this comparison to the entire benchmark, Fig.~\ref{fig:trajectories} confirms that AA-LIO consistently follows the multi-kilometer ground-truth trajectories across all 17 tunnel sequences.

\begin{figure*}[!b]
\centering
\includegraphics[width=\linewidth]{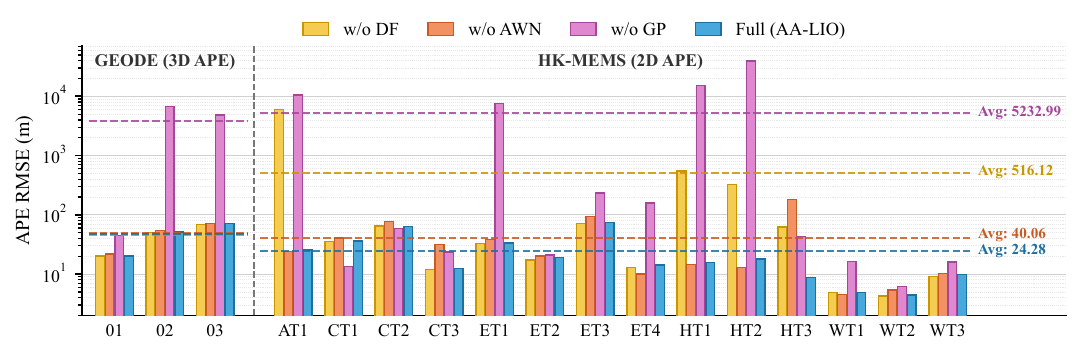}
\caption{Ablation study on GEODE (3D APE RMSE) and HK-MEMS (2D APE RMSE). Dashed horizontal lines indicate the per-dataset mean RMSE of each variant.}
\label{fig:ablation}
\end{figure*}

\subsection{Ablation Study}
To assess the contribution of each proposed component, we perform a leave-one-out ablation across all 17 sequences by removing cross-section dynamic filtering (\textbf{w/o DF}), axial-aware grouped weight normalization (\textbf{w/o AWN}), and 4-DoF gravity-preserving projection (\textbf{w/o GP}, reverting to 6-DoF tight coupling). The results are shown in Fig.~\ref{fig:ablation}.

Removing any single module leads to clear degradation. Without \textbf{DF}, the front and rear surfaces of moving vehicles exhibit axial normals and are mistaken for strong longitudinal constraints, causing severe drift or divergence in traffic-dense sequences (reaching 6024.27~m on \texttt{AT1} and raising the HK-MEMS mean to 516.12~m). Without \textbf{AWN}, longitudinal drift grows markedly in severely degenerate tunnels (e.g., increasing from 8.85~m to 179.56~m on \texttt{HT3}, with the HK-MEMS mean rising to 40.06~m). Without \textbf{GP}, 6 of the 17 sequences diverge sharply under spurious roll and pitch torques, pushing the HK-MEMS mean to 5232.99~m. Although individual ablated variants occasionally show slight gains on sequences with light traffic or richer axial features, \textbf{Full (AA-LIO)} is the only configuration that avoids divergence on all 17 sequences while achieving the lowest HK-MEMS mean (24.28~m) and a stable GEODE mean (47.54~m).

\subsection{Cross-Tunnel Generalization}
We group all 17 sequences into 8 distinct physical tunnels (GEODE \texttt{01}--\texttt{03} and HK-MEMS \texttt{AT}, \texttt{CT}, \texttt{ET}, \texttt{HT}, and \texttt{WT}) and conduct 4-fold cross-validation, training on 6 tunnels and testing on 2 completely unseen tunnels per fold. As reported in Table~\ref{tab:generalization}, the tunnel detector attains 94.92\% mean accuracy (94.01\% mean F1) on unseen tunnels, and cross-section dynamic segmentation achieves 94.71\% mean mIoU (95.47\% mean F1). These results confirm that both lightweight networks generalize well across different LiDAR sensors and tunnel cross-sectional widths.

\begin{table}[t]
\centering
\renewcommand{\arraystretch}{1.08}
\setlength{\tabcolsep}{5pt}
\caption{Cross-tunnel generalization of tunnel determination and cross-section segmentation (6 tunnels for training, 2 unseen tunnels for testing).}
\label{tab:generalization}
\resizebox{\linewidth}{!}{
\begin{tabular}{lccc}
\toprule
Split & Unseen Test Tunnels & Tunnel Det. Acc. (\%) & Dynamic Seg. mIoU (\%) \\
\midrule
Fold 1 & GEODE\_01, AT & 98.23 & 98.27 \\
Fold 2 & GEODE\_02, CT & 92.42 & 92.97 \\
Fold 3 & GEODE\_03, ET & 97.89 & 98.03 \\
Fold 4 & HT, WT & 91.14 & 89.60 \\
\midrule
Mean & -- & 94.92 & 94.71 \\
\bottomrule
\end{tabular}}
\end{table}

\subsection{Runtime Analysis}
Table~\ref{tab:runtime2} breaks down the average CPU-only per-frame runtime of AA-LIO, with values in parentheses denoting active in-tunnel frames. For 10~Hz LiDAR input (100~ms period), the complete pipeline averages 9.25~ms per frame on GEODE and 17.62~ms on HK-MEMS. The tunnel determination CNN takes only 0.53--0.54~ms per frame; even when local axis estimation and YOLO26 cross-section segmentation are both active inside a tunnel, the system runs comfortably in real time on a CPU alone.

\begin{table}[t]
\centering
\renewcommand{\arraystretch}{1.08}
\setlength{\tabcolsep}{3pt}
\caption{Per-module average runtime breakdown of AA-LIO on CPU (ms). Values in parentheses denote active in-tunnel means.}
\label{tab:runtime2}
\resizebox{\linewidth}{!}{
\begin{tabular}{lccccccc}
\toprule
Dataset & Preproc. & \begin{tabular}{@{}c@{}}Tunnel\\Det.\end{tabular} & \begin{tabular}{@{}c@{}}Axis\\Est.\end{tabular} & \begin{tabular}{@{}c@{}}Dynamic\\Filt.\end{tabular} & \begin{tabular}{@{}c@{}}State\\Est.$^\dagger$\end{tabular} & \begin{tabular}{@{}c@{}}Map\\Upd.\end{tabular} & Total \\
\midrule
GEODE & 2.36 & 0.54 & 0.64 (1.95) & 1.17 (3.48) & 2.01 & 2.53 & \phantom{0}9.25 \\
HK-MEMS & 4.83 & 0.53 & 2.01 (4.22) & 2.81 (5.89) & 3.56 & 3.86 & 17.62 \\
\bottomrule
\end{tabular}}
\\[2pt]\footnotesize{$^\dagger$Includes scan-to-map registration with grouped normalization and iSAM2 update.}
\end{table}

\section{Conclusion}
We have presented \textbf{AA-LIO}, an axis-aware LiDAR-inertial odometry system for dynamic and geometrically degenerate road tunnels. Exploiting the tubular geometry of road tunnels, AA-LIO integrates online tunnel determination, local circular-arc axis estimation, cross-section dynamic traffic filtering, axial-aware grouped weight normalization, and 4-DoF gravity-preserving tightly-coupled state estimation to address dynamic interference, longitudinal degeneracy, and long-range altitude drift. Across 17 real-world tunnel sequences from GEODE and HK-MEMS, AA-LIO outperforms nine state-of-the-art methods in localization accuracy and altitude stability, achieves nearly 95\% cross-tunnel generalization accuracy, and runs in real time on a CPU alone.

\bibliography{ref}
\bibliographystyle{IEEEtran}

\end{document}